\documentclass[letterpaper]{article}
\usepackage[preprint]{aaai2027}
\usepackage[hyphens]{url}
\usepackage{graphicx}
\usepackage{natbib}
\usepackage{caption}
\usepackage[T1]{fontenc}
\usepackage[utf8]{inputenc}
\usepackage{amsmath}
\usepackage{amssymb}
\usepackage{amsfonts}
\usepackage{bm}
\usepackage{mathtools}
\usepackage{booktabs,multirow,colortbl}
\usepackage{tabularx}
\usepackage{dsfont} 

\newcolumntype{C}{>{\centering\arraybackslash}X}

\title{Not All Rollouts Teach: Contrast and Consensus in Online RL for Video World Models}
\author{Ziyi Zhou\textsuperscript{\rm 1,2},
Jiayi Wu\textsuperscript{\rm 1},
Zilei Yang\textsuperscript{\rm 2,3},
Yiran Zhang\textsuperscript{\rm 1},
Lingfeng Tan\textsuperscript{\rm 2},
Jiayu Hu\textsuperscript{\rm 2},
Jin Xu\textsuperscript{\rm 2},
Yong Dai\textsuperscript{\rm 2},
Mingkai Zheng\textsuperscript{\rm 1}\corresponding,
Yi Zhang\textsuperscript{\rm 2}\corresponding
}
\affiliations{
\textsuperscript{\rm 1}Southern University of Science and Technology  
\textsuperscript{\rm 2}X-Humanoid  
\textsuperscript{\rm 3}Beihang University
}

\begin{document}
\maketitle

\begin{abstract}
Video world models should predict how a scene evolves in response to a specified physical event, yet online post-training using self-generated rollouts often yields limited gains. We identify two missing ingredients: rollouts must provide informative alternatives for comparison, and the learning objectives must agree on the resulting update. We call these requirements \textit{contrast} and \textit{consensus}. We introduce \texttt{COSMIC} (\underline{CO}ntrastive \underline{S}ampling and \underline{M}ulti-object\underline{I}ve \underline{C}onsensus), an online reinforcement learning framework that operationalizes both principles. We first construct \textbf{\textit{PhysRL}}, a dataset comprising 1,371 target-free image–instruction conditions that pair a visible initial state with a specified physical event. For each condition, \texttt{COSMIC} generates structured alternative futures using antithetic initial-noise pairs, evaluates transition correctness and visual fidelity separately, and applies Sign Conflict-Aware NFT Optimization (\textbf{SCAN}) to suppress samples with conflicting reward-specific advantages. At the behavior-policy anchor, we show that each retained \textbf{SCAN} contribution is locally compatible with both reward objectives, whereas a sign-conflicting sample admits no nonzero compatible update along its NFT direction. With only 1.35K training conditions, \texttt{COSMIC} raises Cosmos-Predict2.5-2B from 81.0 to 82.0 in Overall Score and from 83.9 to 86.0 in Domain Score on PAI-Bench-G. It improves performance across all six domains while maintaining comparable visual quality, and outperforms the official 14B post-trained model by 1.0 Domain points. Our results show that self-generated futures provide effective supervision when they are organized to provide both contrast among rollouts and consensus among objectives. The project page is available at \url{https://zhouziyiaichifeiniu.github.io/cosmic}.
\end{abstract}

\section{Introduction}

\begin{quote}
\itshape
``Uniformity does not lead to continuation;
it is harmony that begets new things.''

\hfill --- Shibo, \textit{Guoyu}
\end{quote}

\begin{figure}[t]
\centering
\includegraphics[width=0.99\columnwidth]{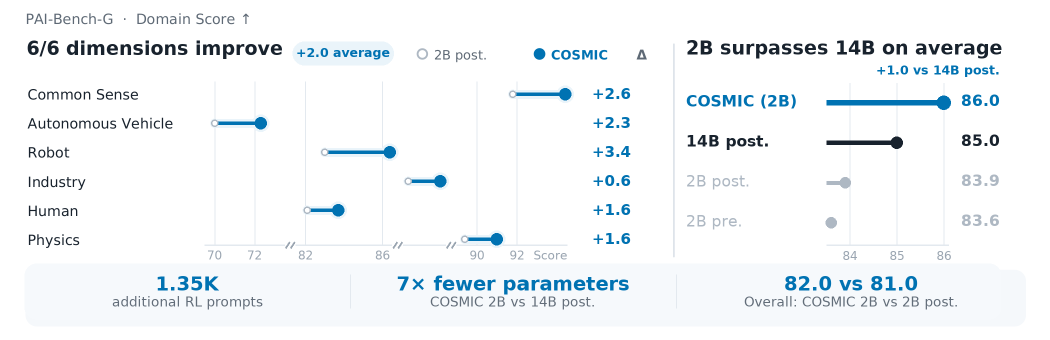}
\caption{
\textbf{Cross-domain transfer of \texttt{COSMIC}.}
With only 1.35K conditions, \texttt{COSMIC} improves performance across all six PAI-Bench-G domains at comparable Quality and exceeds the official
14B post-trained model.
}
\label{fig:teaser}
\end{figure}

Video generation models are increasingly used as \emph{video world
models}: given an observed scene and a transition instruction, they
generate a short-horizon future
trajectory~\cite{cosmospredict25,wan,veo3,seedance20}. This shift changes what
counts as success. A plausible continuation may suffice for video
generation; a world model must predict a future consistent with the observed scene and the requested event. The predicted future must preserve the observed state, generate the transition with plausible dynamics,
and remain visually coherent. This capability supports policy
learning~\cite{unisim,dreamgen,wovr,vlaw}, closed-loop driving
simulation~\cite{gaia1,drivedreamer,drivescape,infinicube}, and
interactive
control~\cite{genie3,dreamzero,hunyuanworld15,cosmospolicy,pelican}.
Yet current models exhibit physical
errors~\cite{videophy,videophy2,phygenbench}, instruction
drift~\cite{ctrlworld,paibench}, and temporal or visual
degradation~\cite{vbench,vbench20}.

Online reinforcement learning (RL) seems a natural solution: sample
several futures per condition, score them, and reinforce those that
perform better within the group. Yet post-training gains remain modest
or uneven~\cite{cosmospredict25,abotphysworld}. Sampling from the
current model keeps rollouts relevant, but the comparison can fail in
two ways. First, a small i.i.d.\ group may contain near-duplicates rollouts or multiple instances of the same failure, revealing little about which behavior is
better~\cite{cai2025qguided}. Second, one rollout may follow the instruction better but
look worse. A weighted sum forces a single ranking, but that ranking
can change with the weights. We refer to meaningful variation as
\emph{contrast} and to agreement between criteria as \emph{consensus}; a
rollout group is informative only when it provides both.

We operationalize this principle in \texttt{COSMIC}
(\textbf{CO}ntrastive \textbf{S}ampling and
\textbf{M}ulti-object\textbf{I}ve \textbf{C}onsensus). First, we
construct \emph{\textbf{PhysRL}}, 1,371 target-free
image--instruction conditions with visually grounded and temporally
explicit transitions. Second, antithetic initial-noise pairs~\cite{antitheticnoise} create structured alternatives while
preserving each rollout's marginal distribution without increasing
rollout cost. Third, we keep a task-conditioned transition reward and
a VideoAlign-based quality reward~\cite{videoalign} separate.
\textbf{Sign Conflict-Aware NFT Optimization} (\textbf{SCAN}) then
reinforces a rollout when both scores are above their group baselines,
suppresses it when both are below, and omits the rollout from the update when the two scores disagree.

\texttt{COSMIC} improves the Cosmos-Predict2.5-2B post-trained baseline on PAI-Bench-G~\cite{paibench}, raising Overall Score from 81.0 to 82.0 and Domain Score from 83.9 to 86.0. The gains span all six domains while Quality remains comparable, and the resulting 2B model exceeds the official 14B post-trained model by $1.0$ Domain points. Ablations support both sides of our design: pairwise antithetic sampling produces more effective rollout groups than i.i.d.\ sampling, while factorized task and quality rewards together with \textbf{SCAN} provide a better task–quality trade-off than approaches based on a single reward or premature reward scalarization. Taken together, these results suggest that the value of on-policy rollouts depends not only on how many futures are sampled, but also on whether they expose informative alternatives and yield a coherent learning signal.

Our contributions are threefold:
\begin{itemize}
\item We identify \emph{contrast} and \emph{consensus} as two complementary properties of rollout-group supervision for online video world-model post-training: the sampled futures should reveal meaningful alternatives, and the retained objectives should provide compatible learning signals.
\item We introduce \texttt{COSMIC}, which instantiates these properties through well-specified, target-free \emph{PhysRL} conditions, antithetic alternative-future sampling, factorized transition and quality rewards, and \textbf{SCAN}. We further provide a local analysis showing why sign-conflicting samples do not admit a common nonzero scalar update at the behavior-policy anchor.
\item We demonstrate consistent cross-domain improvements on PAI-Bench-G: a compact 1.35K-condition \texttt{COSMIC} stage improves performance across all six domains at comparable Quality and enables a 2B model to exceed the official 14B post-trained model by $1.0$ Domain points.
\end{itemize}

\section{Preliminaries}
\label{sec:preliminary}

\subsection{Video Generation Models as Flow Models}
\label{sec:prelim_flow}

Video generation models can be formulated as conditional flow
models~\cite{rectifiedflow,flowmatching}. Given a clean video latent
\(\bm{x}_0\sim p_{\mathrm{data}}\), Gaussian noise
\(\bm{\epsilon}\sim\mathcal{N}(\bm{0},\bm{I})\), and condition \(c\), define
\begin{equation}
\bm{z}_t=(1-t)\bm{x}_0+t\bm{\epsilon},
\qquad
\bm{v}=\bm{x}_0-\bm{\epsilon}.
\end{equation}
The model is trained to predict the velocity \(\bm{v}\):
\begin{equation}
\mathcal{L}_{\mathrm{FM}}(\theta)
=
\mathbb{E}_{\bm{x}_0,\bm{\epsilon},t}
\left[
\left\|
\bm{v}_\theta(\bm{z}_t,t,c)-\bm{v}
\right\|_2^2
\right].
\end{equation}
At inference time, a deterministic ODE
sampler~\cite{neuralode}, denoted by
\(G_\theta(\bm{\epsilon};c)\), starts from
\(\bm{z}_1=\bm{\epsilon}\) and integrates
\(\dot{\bm{z}}_t=-\bm{v}_\theta(\bm{z}_t,t,c)\) from \(t=1\) to \(t=0\).
Thus, for fixed \(\theta\) and \(c\), the initial noise uniquely determines
the generated rollout.

\subsection{Antithetic Noise in Flow Models}
\label{sec:prelim_antithetic}

Antithetic sampling replaces two independent initial noises with a paired
draw \((\bm{\epsilon},-\bm{\epsilon})\):
\begin{equation}
\label{eq:antithetic_pair}
\bm{x}_0^{+}=G_\theta(\bm{\epsilon};c),
\qquad
\bm{x}_0^{-}=G_\theta(-\bm{\epsilon};c).
\end{equation}
\citet{antitheticnoise} show that the learned velocity field often
satisfies an approximate affine antisymmetry,
\begin{equation}
\label{eq:antisymmetry}
\bm{v}_\theta(\bm{x}_t,t,c)
+
\bm{v}_\theta(-\bm{x}_t,t,c)
\approx
2\bm{c}_t,
\end{equation}
where \(\bm{c}_t\) is the condition-dependent center of the flow at time
\(t\). Since each Euler update is linear in \(\bm{v}_\theta\), this relation
is propagated through the sampling trajectory, yielding
\begin{equation}
\bm{x}_0^{-}
\approx
-\bm{x}_0^{+}
+\mathrm{const}(c).
\end{equation}
The paired outputs are therefore negatively correlated. Meanwhile,
\(-\bm{\epsilon}\overset{d}{=}\bm{\epsilon}\), so each output retains the
same marginal distribution as a standard model sample. Prior work has studied antithetic noise in image generation; we evaluate it in video generation, a much higher-dimensional setting.

\subsection{DiffusionNFT with Multiple Rewards}
\label{sec:prelim_nft}

DiffusionNFT~\cite{diffusionnft} optimizes a flow model on the forward
process using a negative-aware flow-matching loss, decoupling model
training from the reverse-process rollout. We adopt the multi-reward
formulation of WorldCompass~\cite{worldcompass}. For a rollout group
\(\{\bm{x}^{(i)}\}_{i=1}^{G}\) scored by \(J\) rewards
\(\{s_j^{(i)}\}_{j=1}^{J}\), let \(\mu_j\) and \(\sigma_j\) be the
within-group mean and standard deviation of reward \(j\). The corresponding
advantage is
\begin{equation}
\label{eq:nft_adv}
a_j^{(i)}
=
\frac{s_j^{(i)}-\mu_j}{\sigma_j}.
\end{equation}
The per-reward advantages are aggregated into an
\emph{optimality probability}
\begin{equation}
\label{eq:nft_optprob}
r^{(i)}
=
\frac{1}{2}
+
\frac{1}{2}\,
\mathrm{clip}\!\left(
\frac{\sum_{j=1}^{J}\lambda_j a_j^{(i)}}{Z},
-1,1
\right),
\end{equation}
where \(\sum_{j=1}^{J}\lambda_j=1\) and \(Z\) is a normalization constant.

Let
\(\bm{v}_{\mathrm{old}}
\coloneqq\bm{v}_{\theta_{\mathrm{old}}}
(\bm{z}_t^{(i)},t,c)\) and
\(\bm{v}_\theta
\coloneqq\bm{v}_\theta(\bm{z}_t^{(i)},t,c)\)
denote the EMA and current-policy predictions, respectively, where
\(\widetilde{\bm{\epsilon}}^{(i)}
\sim\mathcal{N}(\bm{0},\bm{I})\),
\(\bm{z}_t^{(i)}
=(1-t)\bm{x}^{(i)}+t\widetilde{\bm{\epsilon}}^{(i)}\) and
\(\bm{v}^{(i)}
=\bm{x}^{(i)}-\widetilde{\bm{\epsilon}}^{(i)}\).
DiffusionNFT defines the implicit positive and negative velocities
\begin{equation}
\label{eq:nft_velocity}
\begin{aligned}
\bm{v}_\theta^{+}
&=(1-\beta)\bm{v}_{\mathrm{old}}+\beta\bm{v}_\theta,\\
\bm{v}_\theta^{-}
&=(1+\beta)\bm{v}_{\mathrm{old}}-\beta\bm{v}_\theta.
\end{aligned}
\end{equation}
Its training objective is
\begin{equation}
\label{eq:nft_loss}
\begin{aligned}
\mathcal{L}_{\mathrm{NFT}}
=
\mathbb{E}_{t,i}\Big[
&r^{(i)}
\left\|
\bm{v}_\theta^{+}-\bm{v}^{(i)}
\right\|_2^2\\
&+
\bigl(1-r^{(i)}\bigr)
\left\|
\bm{v}_\theta^{-}-\bm{v}^{(i)}
\right\|_2^2
\Big].
\end{aligned}
\end{equation}

\begin{figure*}[t]
    \centering
    \includegraphics[width=0.99\linewidth]{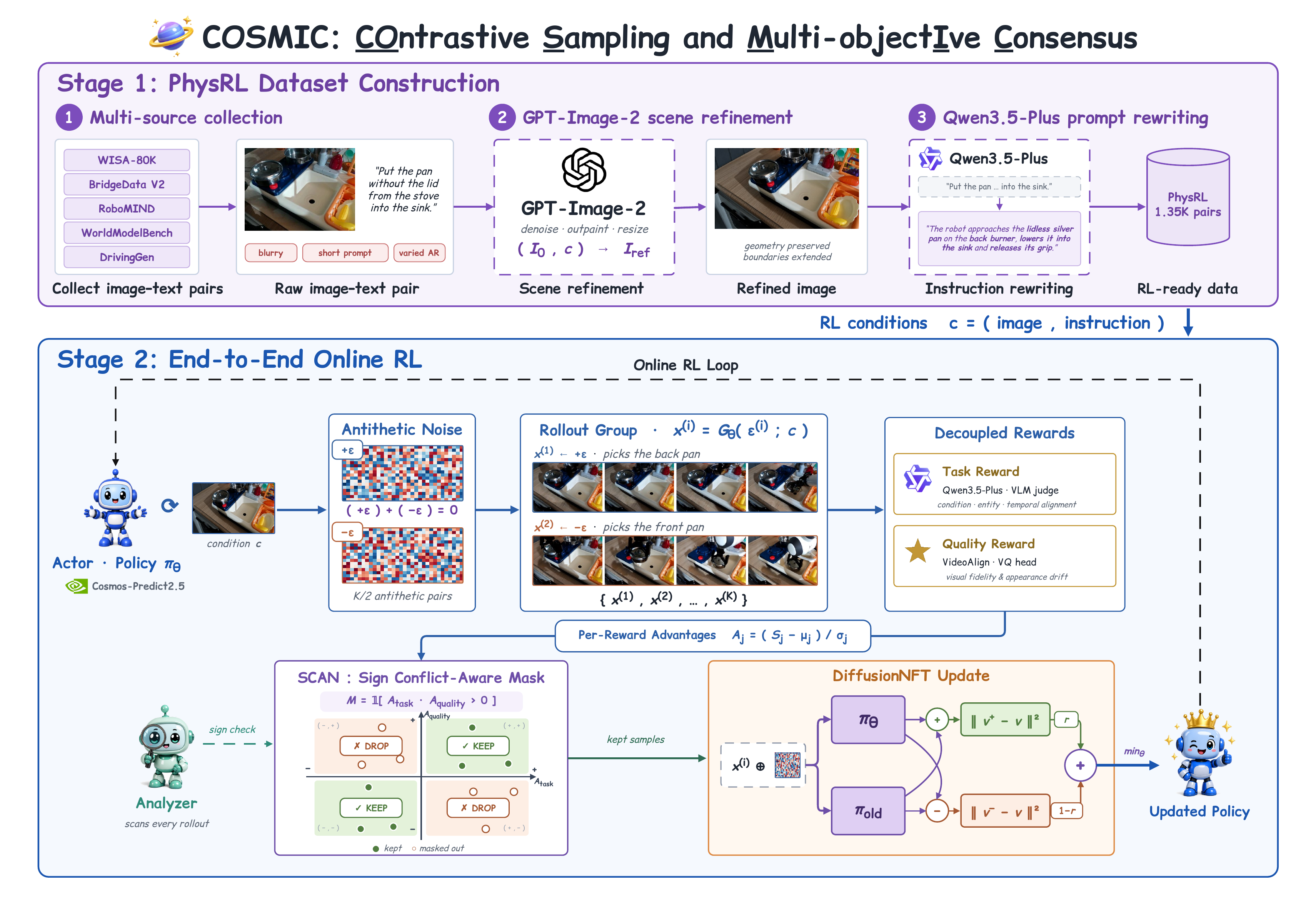}
    \caption{\textbf{Overview of \texttt{COSMIC}.} \texttt{COSMIC} makes finite rollout groups informative and actionable: \textit{\textbf{PhysRL}} builds image--instruction conditions, antithetic noise creates contrasting rollouts, decoupled rewards preserve distinct objectives, and \textbf{SCAN} removes sign-conflicting samples before DiffusionNFT updates.}
    \label{fig:pipeline}
\end{figure*}

\section{Method}

\subsection{\textit{\textbf{PhysRL}} Dataset Construction}
\label{sec:physrl-construction}

RL training for I2W (Image-to-World) generation requires only image--text pairs, without reference videos. However, each pair serves both as the condition for policy generation and as the context for reward-model evaluation. Existing sources exhibit three recurring problems. \emph{1)} A substantial fraction of the images are blurred or otherwise corrupted, obscuring task-relevant objects from the policy and reducing the reliability of VLM-based reward estimates. \emph{2)} Their prompts are often terse and underspecified, stating only the task objective while leaving the intended motion largely unconstrained. Consequently, the policy lacks sufficient guidance for physically plausible transitions, while the reward model lacks explicit criteria for evaluating them. \emph{3)} The images pooled from these sources vary widely in resolution and aspect ratio, and naive resizing to a common format can deform salient structures such as robot arms and vehicles, corrupting the conditioning signal and destabilizing training.

To address these issues, we construct \textbf{\textit{PhysRL}}, a compact, high-quality dataset for I2W RL (Stage~1 in Figure~\ref{fig:pipeline}). It comprises 1,371 image--text pairs from WISA-80K~\cite{wang2025wisa}, BridgeData~V2~\cite{walke2023bridgedata}, RoboMIND~\cite{wu2024robomind}, WorldModelBench~\cite{li2025worldmodelbench}, and DrivingGen~\cite{zhou2026drivinggen}. We filter the first three sources for annotation validity, camera stability, and visual quality, and then perform perceptual-hash deduplication and quota-based diversity sampling; the latter two benchmarks are verified and adopted directly. We then use GPT-Image-2~\cite{openai2026gptimage2} to mitigate visual degradation and outpaint each image onto a common $1280\times704$ canvas matching the I2W model's native resolution. A fixed editing prompt requires the camera viewpoint, objects, and spatial layout to remain unchanged, thereby preserving scene geometry without naive resizing. Finally, conditioned on each standardized image, Qwen3.5-Plus~\cite{qwen2026qwen35} rewrites the annotation using domain-specific templates into a single paragraph grounded in the visible initial state and describes how the intended action or physical process unfolds over time. The resulting conditions combine uniform geometry, high visual fidelity, and temporally explicit instructions, enabling more reliable reward evaluation and stable I2W policy optimization.

\subsection{\texttt{COSMIC}: \underline{CO}ntrastive \underline{S}ampling and \underline{M}ulti-object\underline{I}ve \underline{C}onsensus}

As illustrated in Figure~\ref{fig:pipeline}, each online RL iteration samples a rollout group under condition \(c\), evaluates the rollouts with decoupled task and quality rewards, and converts their group-relative advantages into a DiffusionNFT update. \texttt{COSMIC} makes this supervision informative and actionable: antithetic noise creates within-group contrast, and \textbf{SCAN} retains only samples whose two advantages agree in sign.

\subsubsection{Antithetic Rollout Noise}
\label{sec:antithetic-rollout-noise}

Group-relative optimization relies not only on the marginal quality of individual rollouts, but also on how the finite rollout group is organized. Under a shared image--text condition $\bm{c}$, i.i.d.\ Gaussian sampling produces valid rollouts $G_\theta(\bm{\epsilon};\bm{c})$ (\S\ref{sec:prelim_flow}), but it does not explicitly encourage diversity~\cite{yin2025diverse}. A small group may therefore contain redundant futures that exhibit similar behavior or failure modes, providing limited contrast for relative evaluation.

We introduce structure into the rollout group through antithetic noise. For an even group size $G$, we replace the $G$ i.i.d.\ draws with $G/2$ pairs of the form $(\bm{\epsilon},-\bm{\epsilon})$ introduced in Equation~\ref{eq:antithetic_pair}:
\begin{equation}
\label{eq:antithetic_group}
\begin{gathered}
\{\bm{\epsilon}^{i}\}_{i=1}^{G} = \{\bm{z}_{1},\ldots,\bm{z}_{G/2},-\bm{z}_{1},\ldots,-\bm{z}_{G/2}\}, \\
\bm{z}_{j}\overset{\mathrm{i.i.d.}}{\sim} \mathcal{N}(\bm{0},\mathbf{I}).
\end{gathered}
\end{equation}

Since $-\bm{z}\overset{d}{=}\bm{z}$, every $\bm{\epsilon}^{(i)}$ remains marginally standard Gaussian. Antithetic sampling therefore preserves the distribution of each individual rollout while altering the \emph{joint} structure of the finite group. This distinction is central to our design: the goal is not to change what constitutes a valid model sample, but to organize the samples under the same condition into more informative alternatives. The approximate affine antisymmetry in Equation~\ref{eq:antisymmetry} motivates this pairing. Sampling from $\bm{z}$ and $-\bm{z}$ tends to drive the corresponding trajectories in opposing directions around a condition-dependent center. 

This construction is compatible with the forward-process formulation of DiffusionNFT. The antithetic variables $\bm{\epsilon}^{(i)}$ determine the generated rollouts included in the group, whereas each rollout is subsequently re-noised using an independent $\tilde{\bm{\epsilon}}\sim\mathcal{N}(\bm{0},\mathbf{I})$ when constructing the training state for Equation~\ref{eq:nft_loss}. Thus, the antithetic dependence is introduced during rollout-group construction without replacing the independent re-noising used by the NFT objective. This argument is specific to forward-process optimization and does not
apply to reverse-trajectory objectives such as Flow-GRPO~\citep{liu2025flowgrpo}.

\subsubsection{Decoupled Multi-Objective Rewards}
\label{2reward_method}

The reward model determines the direction of policy optimization, and a poorly specified reward can induce reward hacking. This risk is amplified in I2W generation because the objective is intrinsically \emph{multi-objective}; optimizing a single axis such as instruction following almost invariably degrades visual fidelity. We therefore decouple the supervisory signal into two complementary components.

Given the condition image $c$, prompt $p$, and generated video $\mathbf{x}$, a VLM evaluator produces the scalar task reward
\[
r_{\mathrm{task}} \;=\; f_{\mathrm{VLM}}\bigl(\mathcal{T}_{\mathrm{task}}(c, \mathbf{x}, p)\bigr) \;\in\; [0,1],
\]
where $\mathcal{T}_{\mathrm{task}}$ denotes the evaluation template. The evaluator jointly assesses \emph{condition consistency}, \emph{entity correctness}, and \emph{action--temporal alignment}, measuring whether the video follows the instruction and faithfully depicts the intended physical event. We use Qwen3.5-plus~\cite{qwen2026qwen35} as the task-reward evaluator because of its ability to extract fine-grained temporal relationships.

The task reward governs \emph{what} the video depicts but provides no incentive for \emph{how well} it is depicted. Because \textbf{\textit{PhysRL}} provides condition images of relatively high visual quality, appearance drift is immediately perceptible; moreover, optimizing the task reward alone tends to produce physically plausible yet visually suboptimal solutions. We therefore use the visual-quality head of VideoAlign~\cite{videoalign} as the quality reward $r_{\mathrm{quality}}$.

\subsubsection{Sign Conflict-Aware NFT Optimization}
\label{scan_method}

The task and quality rewards provide supervision for distinct objectives and differ substantially in scale and dynamic range. Equation~\ref{eq:nft_adv} therefore group-normalizes them independently into advantages $a_t^{(i)}$ and $a_q^{(i)}$, after which Equation~\ref{eq:nft_optprob} aggregates the two advantages into an optimality probability.

This composition exposes a pervasive yet under-examined failure mode. Empirically, a substantial fraction of samples within each group have \emph{sign-conflicting} advantages across the two reward dimensions. Such samples are detrimental in two compounding ways: \emph{(i)} the advantages partially cancel, pulling the optimality probability toward the neutral value of $0.5$ and attenuating the effective gradient magnitude; and \emph{(ii)} they provide conflicting supervision across the two reward dimensions, making them unreliable training instances for scalarized NFT optimization.

To resolve this conflict, we propose \emph{\textbf{S}ign \textbf{C}onflict-\textbf{A}ware \textbf{N}FT Optimization} (\textbf{SCAN}). \textbf{SCAN} examines every rollout for advantage-sign disagreement and masks conflicting samples before constructing the NFT training loss. Analyzing Equation~\ref{eq:nft_loss} shows that the negative gradient contributed by rollout $i$ factorizes into a reward-dependent scalar and a reward-independent vector:
\begin{equation}
\label{eq:scan_factorization}
\begin{gathered}
-\nabla_{\theta}\mathcal{L}_{NFT}^{(i)} = b_{i}h_{i}.
\end{gathered}
\end{equation}
Here, $b_i = 2r^{(i)} - 1 \in [-1, 1]$ is the clipped scalarized advantage. The vector $h_i$ is defined as
\begin{equation}
h_i := 2\beta J_i^\top (v^{(i)} - v_{old}).
\end{equation}
where $J_i$ denotes the model Jacobian $\frac{\partial v_{\theta}}{\partial \theta}$, $v^{(i)}$ is the target velocity, and $v_{old}$ is the frozen EMA prediction. Crucially, $h_i$ specifies a shared gradient direction determined entirely by the model parameters and re-noising draw, with no explicit dependence on reward signals or aggregation weights.

Because $h_i$ is fixed for both objectives, any non-zero scalar coefficient $b_i$ inevitably aligns with one reward at the expense of the other when their advantages disagree. \textbf{SCAN} therefore applies a binary mask $m_i$ based on whether the advantage signs agree before the gradient step:
\begin{equation}
\begin{gathered}
m_i = \mathds{1}[a_t^{(i)} a_q^{(i)} > 0].
\end{gathered}
\end{equation}
Under the local NFT factorization, the resulting masked NFT signal is
\begin{equation}
\begin{gathered}
\Delta_i^{SCAN} = m_i b_i h_i.
\end{gathered}
\end{equation}

This construction yields a simple mask-consistency property: every retained sample has reward advantages with compatible signs, and its scalarized NFT coefficient is aligned with each nonzero per-reward advantage. Let $g_{ij} = a_j^{(i)} h_i$ denote the objective-specific local preference vector for reward $j \in \{t, q\}$. For every retained rollout ($m_i=1$), the retained NFT signal is aligned with both reward-specific local preferences:
\begin{equation}
\label{eq:scan_guarantee}
\langle\Delta_i^{SCAN}, g_{ij}\rangle = m_i b_i a_j^{(i)} \|h_i\|_2^2 \ge 0, \quad \forall j \in \{t, q\}.
\end{equation}

Conversely, for any sign-conflicting sample ($a_t^{(i)}a_q^{(i)}<0$) with $h_i\neq0$, the zero update is the only update in the sample-induced scalar subspace that is a first-order non-ascent direction for both reward-specific local NFT surrogates. Under the binary keep-or-drop decision, masking is therefore the conservative max--min choice with respect to the worst-case reward-specific directional gain; it is unique whenever $b_i h_i\neq0$.

\section{Experiments}

\newcolumntype{Y}[1]{>{\centering\arraybackslash}p{#1}}

\begin{table*}[t]
  \centering
  \begingroup
  \small
  \setlength{\tabcolsep}{2.4pt}
  \renewcommand{\arraystretch}{1.06}

  \begin{tabularx}{\textwidth}{
    >{\raggedright\arraybackslash}X
    Y{0.062\textwidth}
    Y{0.064\textwidth}
    *{6}{Y{0.046\textwidth}}
    Y{0.072\textwidth}
    Y{0.072\textwidth}
  }
    \toprule
    \multirow{2}{*}{\textbf{Model}}
      & \multirow{2}{*}{\textbf{Params}}
      & \multicolumn{1}{c}{\multirow{2}{*}{\textbf{Overall}}}
      & \multicolumn{6}{c}{\textbf{Dimension Scores}}
      & \multicolumn{2}{c}{\textbf{Averages}} \\
    \cmidrule(lr){4-9}
    \cmidrule(l){10-11}
      & &
      & \textbf{CS}
      & \textbf{AV}
      & \textbf{RO}
      & \textbf{IN}
      & \textbf{HU}
      & \textbf{PH}
      & \textbf{Domain}
      & \textbf{Quality} \\
    \midrule

    \rowcolor[gray]{0.96}
    \multicolumn{11}{l}{\textit{Proprietary Models}} \\

    Veo3
      & --
      & 82.2
      & 93.0
      & 72.1
      & 88.8
      & 89.0
      & 84.4
      & 89.7
      & 86.8
      & 77.6 \\

    \addlinespace[1.5pt]
    \rowcolor[gray]{0.96}
    \multicolumn{11}{l}{\textit{Open-Source Models}} \\

    HunyuanVideo-I2V
      & 13B
      & 77.6
      & 86.7
      & 60.3
      & 68.9
      & 82.4
      & 75.8
      & 85.8
      & 77.1
      & 78.0 \\

    CogVideoX1.5
      & 5B
      & 78.4
      & 88.7
      & 64.4
      & 73.6
      & 84.6
      & 79.1
      & 88.7
      & 80.3
      & 76.6 \\

    Cosmos-Predict2
      & 2B
      & 79.7
      & 91.2
      & 70.7
      & 81.9
      & 86.4
      & 83.1
      & 88.1
      & 84.2
      & 75.2 \\

    Cosmos-Predict2
      & 14B
      & 80.0
      & 92.5
      & 69.8
      & 81.3
      & 86.6
      & 82.4
      & 89.2
      & 84.3
      & 75.8 \\

    Wan2.1-I2V
      & 14B
      & 80.8
      & 92.5
      & 69.4
      & 79.6
      & 87.2
      & 83.4
      & 89.5
      & 84.3
      & 77.3 \\

    Wan2.2-TI2V
      & 5B
      & 81.3
      & 92.2
      & 69.1
      & 82.9
      & 86.4
      & 83.3
      & 90.3
      & 84.7
      & 77.9 \\

    Wan2.2-I2V
      & 27B
      & 82.3
      & 94.1
      & 73.0
      & 86.8
      & 88.6
      & 84.5
      & 92.7
      & 87.1
      & 77.5 \\

    \addlinespace[1.5pt]
    \rowcolor[gray]{0.96}
    \multicolumn{11}{l}{\textit{Our Evaluations}} \\

    Wan2.1-I2V
      & 14B
      & 80.6
      & 93.7
      & 66.1
      & 82.9
      & 87.0
      & 82.4
      & 90.9
      & 83.8
      & 77.3 \\

    Wan2.1-I2V + ABot-PhysWorld
      & 14B
      & 80.1
      & 93.5
      & 66.9
      & 83.0
      & 83.8
      & 80.3
      & 89.8
      & 82.9
      & 77.4 \\

    Cosmos-Predict2.5 [pre.]
      & 14B
      & 81.2
      & 91.4
      & 70.6
      & 83.4
      & 86.4
      & 83.9
      & 90.8
      & 84.4
      & 77.9 \\

    Cosmos-Predict2.5 [post.]
      & 14B
      & 81.6
      & 92.8
      & 69.8
      & 85.4
      & 87.8
      & 83.5
      & 90.9
      & 85.0
      & 78.2 \\

    \addlinespace[1pt]

    Cosmos-Predict2.5 [pre.]
      & 2B
      & 80.7
      & 91.2
      & 71.2
      & 81.7
      & 86.5
      & 82.2
      & 89.0
      & 83.6
      & 77.8 \\

    Cosmos-Predict2.5 [post.]
      & 2B
      & 81.0
      & 91.8
      & 70.0
      & 83.0
      & 87.3
      & 82.1
      & 89.4
      & 83.9
      & \textbf{78.1} \\

    \rowcolor[gray]{0.92}
    \textbf{Cosmos-Predict2.5 [post.] + Ours}
      & \textbf{2B}
      & \textbf{82.0}
      & \textbf{94.4}
      & \textbf{72.3}
      & \textbf{86.4}
      & \textbf{87.9}
      & \textbf{83.7}
      & \textbf{91.0}
      & \textbf{86.0}
      & 77.9 \\

    \bottomrule
  \end{tabularx}
  \endgroup

  \caption{
    \textbf{Evaluation results on PAI-Bench-G.}
    Proprietary and open-source results are taken from the official
    benchmark; ``Our Evaluations'' lists the results of our runs. Bold marks the best result among the matched 2B Cosmos-Predict2.5 configurations in each column. 
  }
  \label{tab:predict_results}
\end{table*}

\subsection{Experiment Setup}

\paragraph{Training Setup.}
We apply \texttt{COSMIC} to the official post-trained
Cosmos-Predict2.5-2B checkpoint~\cite{cosmospredict25} using
\textit{\textbf{PhysRL}}. In our evaluations, each model generates
93-frame clips at 16~FPS.

\paragraph{Evaluation Setup.}
We evaluate on PAI-Bench-G~\cite{paibench}, developed from
PBench~\cite{nvidia2025pbench} and used to evaluate successive Cosmos models.
Its 5636 questions span common sense (CS), autonomous driving (AV),
robotics (RO), industry (IN), human activity (HU), and physics (PH).
We report the VQA-based \emph{Domain Score}, computed using
Qwen3-VL-235B~\cite{Qwen3-VL} and
GPT-5.4-mini~\cite{openai2026gpt54mini}, as well as the corresponding
\emph{Quality Score}. Furthermore, we report the human-evaluated pairwise win--tie--loss rates against baselines.

\paragraph{Baselines.}
We compare with pre-trained and post-trained the 2B and 14B variants of Cosmos-Predict2.5,
and with ABot-PhysWorld~\cite{abotphysworld}. For broader context,
we include the official PAI-Bench-G results for Veo3,
HunyuanVideo-I2V~\cite{kong2024hunyuanvideo},
CogVideoX1.5~\cite{yang2025cogvideoxtexttovideodiffusionmodels},
Cosmos-Predict2~\cite{liu2025world}, and the Wan family~\cite{wan}.

\subsection{Main Results}

\paragraph{Overall Performance.}
Table~\ref{tab:predict_results} shows that \texttt{COSMIC} raises the Overall score of the post-trained 2B backbone from 81.0 to 82.0 and its Domain score from 83.9 to 86.0. The gains span all six domains, led by robotics
($83.0\!\rightarrow\!86.4$) and common sense
($91.8\!\rightarrow\!94.4$), while Quality remains comparable
(77.9 vs.\ 78.1). The resulting 2B model
also exceeds the post-trained 14B checkpoint in Overall and Domain
scores (82.0/86.0 vs.\ 81.6/85.0), while approaching the strongest
27B and proprietary models.

\begin{figure}[t]
    \centering
    \includegraphics[width=0.99\linewidth]{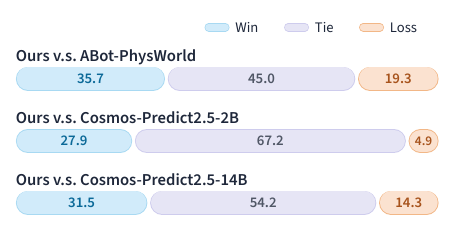}
    \caption{\textbf{Pairwise preference against three baselines.}}
    \label{fig:win-tie-loss}
\end{figure}

The pairwise results in Figure~\ref{fig:win-tie-loss} agree with the
aggregate scores: \texttt{COSMIC} records more wins than losses against
every baseline. Its win-or-tie rates against ABot-PhysWorld and the
post-trained Cosmos-Predict2.5-2B and 14B models are 80.7\%, 95.1\%,
and 85.7\%, respectively.

\paragraph{Data Efficiency.}
As shown in Table~\ref{tab:data_efficiency}, starting from the official
post-trained 2B checkpoint, \texttt{COSMIC} uses only 1.35K additional RL conditions to improve the Overall and Domain scores by 1.0 and 2.1 points, respectively. It thereby
outperforms the $7{\times}$-larger post-trained 14B model in both
Overall and Domain. By contrast, ABot-PhysWorld uses 768K SFT and 64K
RL samples but lowers its Wan2.1-I2V-14B backbone's Overall and Domain
scores by 0.5 and 0.9 points, respectively. Together, these results
show that a compact, well-specified condition set can support effective
online RL adaptation.

\begin{table}[t]
  \centering
  \begingroup
  \small
  \setlength{\tabcolsep}{2.2pt}
  \renewcommand{\arraystretch}{1.06}

  \def\metricbase#1{\shortstack[c]{
      #1\\[-0.35ex]
      {\scriptsize\phantom{(+0.0)}}
    }}

  \def\metricdelta#1#2{\shortstack[c]{
      #1\\[-0.35ex]
      {\scriptsize\color[gray]{0.45}(#2)}
    }}

  \begin{tabularx}{\columnwidth}{
    >{\raggedright\arraybackslash}X
    c c c
    c c c
  }
    \toprule
    \multirow{2}{*}{\textbf{Method}}
      & \multicolumn{3}{c}{\textbf{Training Samples}}
      & \multicolumn{3}{c}{\textbf{PAI-Bench-G}} \\
    \cmidrule(lr){2-4}
    \cmidrule(l){5-7}
      & \textbf{Pre.}
      & \textbf{SFT}
      & \textbf{RL}
      & \textbf{Overall}
      & \textbf{Domain}
      & \textbf{Quality} \\
    \midrule

    \rowcolor[gray]{0.96}
    \multicolumn{7}{l}{\textit{Cosmos-Predict2.5-2B}} \\

    \hspace{0.4em}[pre.]
      & 200M
      & --
      & --
      & \metricbase{80.7}
      & \metricbase{83.6}
      & \metricbase{77.8} \\

    \hspace{0.4em}[post.]
      & --
      & 17M
      & 8K
      & \metricdelta{81.0}{+0.3}
      & \metricdelta{83.9}{+0.3}
      & \metricdelta{\textbf{78.1}}{+0.3} \\

    \rowcolor[gray]{0.92}
    \hspace{0.4em}\textbf{+ Ours}
      & --
      & --
      & \textbf{1.35K}
      & \metricdelta{\textbf{82.0}}{+1.0}
      & \metricdelta{\textbf{86.0}}{+2.1}
      & \metricdelta{77.9}{-0.2} \\

    \addlinespace[1.5pt]
    \rowcolor[gray]{0.96}
    \multicolumn{7}{l}{\textit{Cosmos-Predict2.5-14B}\enspace
      {\scriptsize($7\times$ params)}} \\

    \hspace{0.4em}[pre.]
      & 200M
      & --
      & --
      & \metricbase{81.2}
      & \metricbase{84.4}
      & \metricbase{77.9} \\

    \hspace{0.4em}[post.]
      & --
      & 17M
      & 8K
      & \metricdelta{81.6}{+0.4}
      & \metricdelta{85.0}{+0.6}
      & \metricdelta{78.2}{+0.3} \\

    \addlinespace[1.5pt]
    \rowcolor[gray]{0.96}
    \multicolumn{7}{l}{\textit{Wan2.1-I2V-14B-480P}\enspace
      {\scriptsize($7\times$ params)}} \\

    \hspace{0.4em}[pre.]
      & --
      & --
      & --
      & \metricbase{80.6}
      & \metricbase{83.8}
      & \metricbase{77.3} \\

    \hspace{0.4em}+ ABot-PW
      & --
      & 768K
      & 64K
      & \metricdelta{80.1}{-0.5}
      & \metricdelta{82.9}{-0.9}
      & \metricdelta{77.4}{+0.1} \\

    \bottomrule
  \end{tabularx}
  \endgroup

  \caption{
    \textbf{Incremental data efficiency.}
    Starting from the post-trained 2B checkpoint, our method achieves
    the best Overall and Domain scores among the compared adaptation
    settings with 1.35K additional RL conditions.
  }
  \label{tab:data_efficiency}
\end{table}

\subsection{Qualitative Results}

\begin{figure}[t]
    \centering
    \includegraphics[width=0.99\linewidth]{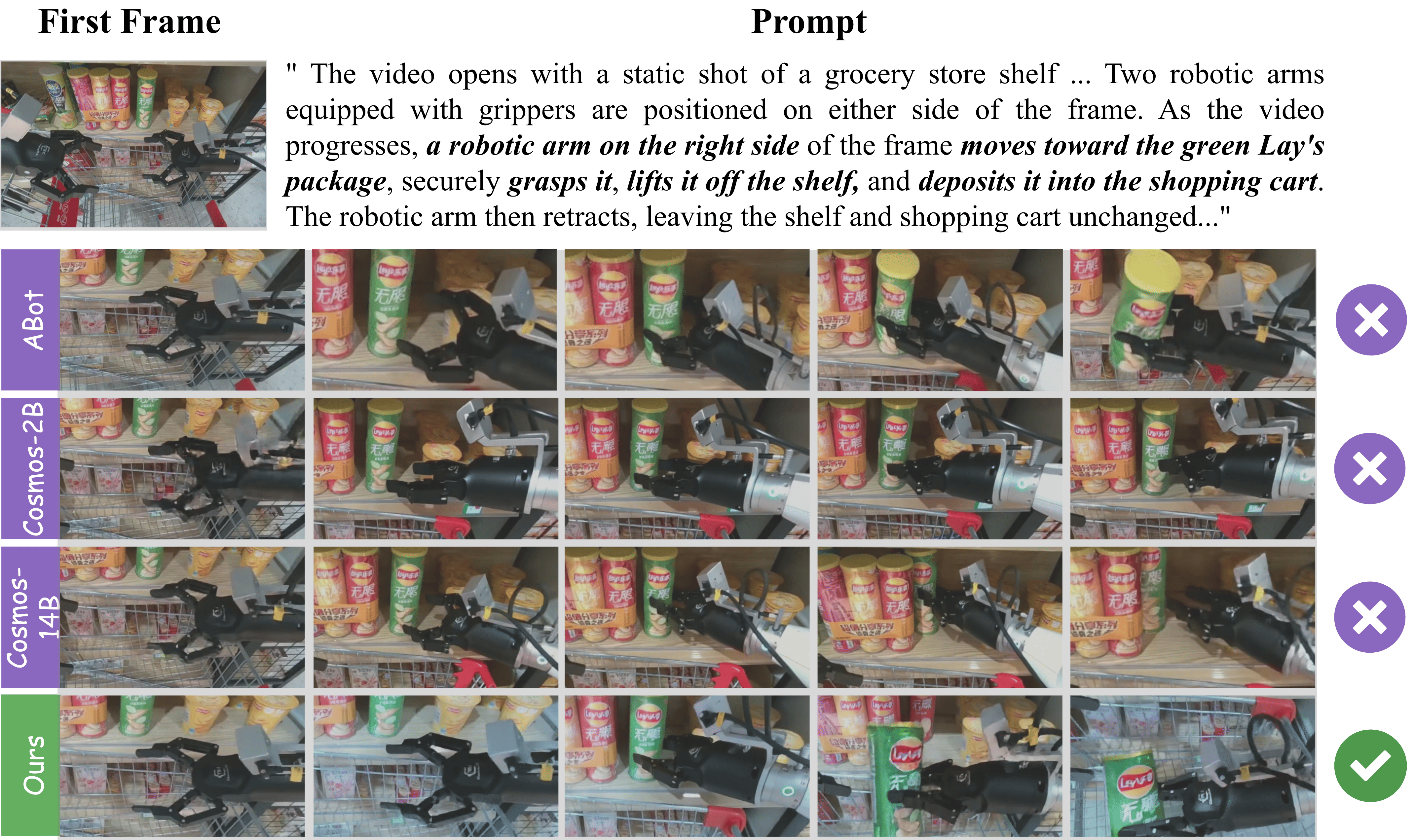}
    \caption{\textbf{Qualitative comparison.}
    The robotic arm on the right grasps the green Lay's package and lifts it
    from the shelf.}
    \label{fig:qualitative}
\end{figure}

Figure~\ref{fig:qualitative} presents a representative comparison with
ABot-PhysWorld and Cosmos-Predict2.5-2B/14B. ABot-PhysWorld produces an
implausible interaction in which the robotic gripper crushes and deforms
the package instead of grasping and lifting it. Both Cosmos-Predict2.5 variants also fail to complete the instructed action, revealing limitations
in instruction following and physical transition prediction. In contrast,
our model preserves the package structure and surrounding scene while
executing the requested grasp-and-lift transition. This example illustrates
our model’s stronger alignment with both the specified event and the physical state
of the scene.

\subsection{Ablation Study}

All ablations use the post-trained Cosmos-Predict2.5-2B backbone with
otherwise identical settings and isolate condition refinement, reward
design, rollout-group construction, and multi-objective optimization.

\begin{table}[t]
\centering
\small
\setlength{\tabcolsep}{4pt}
\renewcommand{\arraystretch}{1.05}
\begin{tabular}{@{}ccccc@{}}
\toprule
\textbf{Task RM} & \textbf{Quality RM} & \textbf{Overall} & \textbf{Domain} & \textbf{Quality} \\
\midrule
Qwen3-VL\textsuperscript{+}
& $\checkmark$ & 81.6 & \textbf{86.0} & 77.2 \\

Qwen3.5\textsuperscript{+}
& -- & 81.3 & 85.2 & 77.4 \\

--
& $\checkmark$ & 81.3 & 84.5 & \textbf{78.1} \\

\midrule
Qwen3.5\textsuperscript{+}
& $\checkmark$ & \textbf{82.0} & 86.0 & 77.9 \\
\bottomrule
\end{tabular}
\caption{
\textbf{Reward ablation.}
Qwen3-VL\textsuperscript{+} and Qwen3.5\textsuperscript{+}
denote \texttt{qwen3-vl-plus} and \texttt{qwen3.5-plus}, respectively.
VideoAlign~\cite{videoalign} provides the quality reward.
The last row is our full configuration.
}
\label{tab:reward_model_comparison}
\end{table}

\paragraph{Decoupled Rewards.}
Table~\ref{tab:reward_model_comparison} shows why both task correctness
and visual quality are needed. With Qwen3.5\textsuperscript{+}
as the task evaluator, adding the quality reward improves Overall,
Domain, and Quality from 81.3/85.2/77.4 to 82.0/86.0/77.9.
Quality-only optimization achieves the highest Quality score (78.1)
but gives the lowest Domain score (84.5). Using Qwen3-VL
\textsuperscript{+} together with the quality reward matches the full
configuration’s Domain score (86.0), but yields lower Overall and Quality
scores (81.6/77.2 vs.\ 82.0/77.9). The full configuration therefore
provides the best overall balance.

\begin{table}[t]
  \centering
  \small
  \setlength{\tabcolsep}{2.5pt}
  \begin{tabularx}{\linewidth}{@{}l*{7}{C}@{}}
    \toprule
    \textbf{Noise} & \textbf{CS} & \textbf{AV} & \textbf{RO}
    & \textbf{IN} & \textbf{HU} & \textbf{PH} & \textbf{Avg} \\
    \midrule
    Pairwise
      & 94.4 & 72.3 & 86.4
      & 87.9 & 83.7 & 91.0 & 86.0 \\
    i.i.d.
      & 94.8 & 71.0 & 84.7
      & 86.3 & 83.4 & 90.1 & 85.1 \\
    $K$-antithetic
      & 94.4 & 69.1 & 86.4
      & 87.6 & 83.8 & 92.5 & 85.6 \\
    \bottomrule
  \end{tabularx}
  \caption{\textbf{Rollout-noise ablation.}
  We compare pairwise antithetic (ours), i.i.d., and
  $K$-antithetic sampling~\cite{antitheticnoise}.}
  \label{tab:noise-ablation}
\end{table}

\paragraph{Rollout-Group Construction.}
Table~\ref{tab:noise-ablation} isolates the effect of how the finite rollout group is organized. In $K$-antithetic sampling, all $K$ group members are jointly
constructed with equal pairwise noise correlation $-1/(K-1)$
~\cite{antitheticnoise}; our pairwise variant instead uses independent
$(\bm{z},-\bm{z})$ pairs. Pairwise sampling achieves the highest average
Domain score (86.0), improving over i.i.d.\ sampling by 0.9 points and
$K$-antithetic sampling by 0.4 points. Although no sampler dominates every domain, the pairwise construction gives the strongest aggregate
result, supporting the practical value of structuring each finite
rollout group with opposed pairs.

\begin{table}[t]
  \centering
  \small
  \setlength{\tabcolsep}{2pt}
  \begin{tabularx}{\linewidth}{@{}ll*{7}{C}@{}}
    \toprule
    \textbf{Conditions} & \textbf{Opt.}
    & \textbf{CS} & \textbf{AV} & \textbf{RO}
    & \textbf{IN} & \textbf{HU} & \textbf{PH} & \textbf{Avg} \\
    \midrule
    Original & SCAN
      & 92.7 & 70.0 & 85.3 & 87.5 & 83.0 & 91.5 & 85.0 \\
    \textit{\textbf{PhysRL}} & SCAN
      & 94.4 & 72.3 & 86.4
      & 87.9 & 83.7 & 91.0 & 86.0 \\
    \textit{\textbf{PhysRL}} & EMAR
      & 93.6 & 71.7 & 83.9 & 87.3 & 82.8 & 91.4 & 85.1 \\
    \bottomrule
  \end{tabularx}
  \caption{\textbf{Condition and optimization ablations.}
  Adjacent-row comparisons isolate condition refinement and
  multi-objective optimization, respectively.}
  \label{tab:condition-scan-ablation}
\end{table}

\paragraph{Condition Refinement and SCAN.}
In Table~\ref{tab:condition-scan-ablation}, \emph{Original} denotes the
conditions before GPT-Image-2 processing and Qwen3.5-Plus rewriting.
With SCAN fixed, the final \textit{\textbf{PhysRL}} conditions improve
five of the six domains and raise the average Domain score from 85.0
to 86.0, despite a small decrease in physics (91.5 to 91.0). With
\textit{\textbf{PhysRL}} fixed, SCAN likewise achieves better results than EMAR (EMA Reward) in five domains and raises the average from 85.1 to 86.0, while physics
decreases from 91.4 to 91.0. These comparisons separately support
condition refinement and reward-wise consensus.

\section{Related Work}

\subsection{Video World Models}

Video models
\citep{cosmospredict25,wan,veo3,seedance20,kong2024hunyuanvideo,yang2025cogvideoxtexttovideodiffusionmodels}
have substantially advanced video synthesis and are increasingly deployed as world models for embodied learning
\citep{unisim,dreamgen,wovr,vlaw,huang2025ladi,huang2025adapower},
closed-loop driving
\citep{gaia1,drivedreamer,drivescape,infinicube},
and interactive world modeling
\citep{genie3,dreamzero,hunyuanworld15,cosmospolicy}.
Despite their visual appeal, reliably predicting a requested future remains challenging. Generated clips may violate object permanence, contact dynamics, or spatial relations, drift from the specified state change, or lose temporal and visual coherence. These failures are particularly acute in Image-to-World settings, where the predicted future must remain faithful to both the observed initial state and the requested physical event. Our work studies online post-training for this setting, seeking to improve transition correctness without sacrificing visual fidelity.

\subsection{Reinforcement Learning for Video Generation Models}

RL has driven recent breakthroughs in large language models~\cite{deepseekr1,openaio3}, and the same paradigm has been adapted to diffusion models~\cite{black2024ddpo,fan2023dpok,diffusionnft,liu2025flowgrpo,dancegrpo}. Extending these techniques to video generation, however, is far from straightforward: expensive video rollouts and the lack of mature video reward models make naive online RL prohibitively costly. To avoid on-policy sampling, recent work~\cite{abotphysworld,phygdpo} curates offline preference data and applies DPO-style updates. However, supervision from a fixed preference distribution can become increasingly mismatched with the evolving policy, particularly in video generation, where preference pairs are scarce and expensive to obtain~\cite{pgdpo}. \citet{cosmospredict25} explore online GRPO for video-world simulation but report only modest gains over the pre-trained baseline. Beyond the need to reduce rollout cost, effective online RL also depends on the supervision extracted from each finite rollout group. Our work frames this problem through \emph{contrast} and \emph{consensus}: sampled futures should provide informative alternatives, while the retained learning signal should be supported by both transition correctness and visual quality.

\section{Conclusion}

We present \texttt{COSMIC}, an online RL framework for Image-to-World generation based on the premise that sampled futures must provide informative alternatives and the optimization objectives must yield compatible learning signals. \textit{\textbf{PhysRL}} provides geometry-preserving conditions for both rollout generation and reward evaluation. Antithetic sampling introduces structured within-group contrast without changing individual rollout marginals. Factorized task and quality rewards expose objective disagreement, while SCAN retains only sign-consistent updates. On PAI-Bench-G, \texttt{COSMIC} improves performance across all six domains, raises the post-trained 2B model's Domain Score from 83.9 to 86.0 while maintaining the Quality Score comparable, and outperforms the official post-trained 14B model by 1.0 point in Domain Score. These results suggest that effective online RL depends not simply on sampling more futures, but on organizing informative comparisons and selecting updates supported across objectives. Although \texttt{COSMIC} is designed to be dataset-agnostic, our current  experiments are limited to the 2B backbone because of computational constraints. Evaluating \texttt{COSMIC} on larger backbones and a broader range of datasets remains an important direction for future work.

\bibliography{aaai2027}

\end{document}